\documentclass[runningheads]{llncs}
\usepackage[letterpaper,margin=1in]{geometry}

\usepackage[T1]{fontenc}
\usepackage{textcomp}
\usepackage{graphicx}
\usepackage{booktabs}
\usepackage[table]{xcolor}
\usepackage{tikz}
\usetikzlibrary{shapes,backgrounds,calc,arrows,arrows.meta,patterns,matrix,positioning,fit}
\usepackage{pgfplots}
\pgfplotsset{compat=1.18}
\usepgfplotslibrary{groupplots}
\usepgfplotslibrary{fillbetween}
\usepackage{listings}
\usepackage{float}
\usepackage{tabularx}
\usepackage{hyperref}
\usepackage{xurl}
\usepackage{orcidlink}
\renewcommand{\orcidID}[1]{\orcidlink{#1}}

\definecolor{leidenblue}{RGB}{0,46,104}
\definecolor{recall}{RGB}{22,163,74}
\definecolor{precision}{RGB}{37,99,235}
\definecolor{f1color}{RGB}{234,88,12}
\definecolor{colorgray}{RGB}{156,163,175}
\definecolor{codebg}{RGB}{248,250,252}
\definecolor{codeborder}{RGB}{203,213,225}
\definecolor{keywordcolor}{RGB}{124,58,237}
\definecolor{stringcolor}{RGB}{220,38,38}
\definecolor{commentcolor}{RGB}{107,114,128}

\lstdefinelanguage{yaml}{
  keywords={true,false,null},
  keywordstyle=\color{keywordcolor}\bfseries,
  basicstyle=\ttfamily\small,
  sensitive=false,
  comment=[l]{\#},
  commentstyle=\color{commentcolor}\itshape,
  stringstyle=\color{stringcolor},
  morestring=[b]',
  morestring=[b]",
}
\begin{document}
\raggedbottom

\title{Adaptive Data Profiling with ML-Based Quality Checks for ETL Pipeline Quality and Cost Optimization}
\titlerunning{Adaptive Data Profiling for ETL Quality and Cost}

\author{Koorosh~Komeili~Zadeh\orcidID{0009-0001-4947-5504}\thanks{Corresponding author.} \and Joost~Visser\orcidID{0000-0003-0158-3095} \and Jan~N.~van~Rijn\orcidID{0000-0003-2898-2168}}
\authorrunning{K. Komeili Zadeh et al.}

\institute{Leiden Institute of Advanced Computer Science (LIACS),\\
Leiden University, Leiden, The Netherlands\\
\email{info@kooroshkz.com}\\
\email{\{j.m.w.visser, j.n.van.rijn\}@liacs.leidenuniv.nl}}

\maketitle

\begin{abstract}
Extract, Transform, Load (ETL) pipelines guard data quality mostly with rule-based checks. These catch type, null, and range violations, but not values that are technically valid yet far from the historical norm. We study whether a lightweight, per-column machine-learning layer can flag such deviations at the point where data first enters the pipeline, following the shift-left principle. We build a complete ETL pipeline and add an \emph{adaptive profiler}: for each configured column an Optuna search selects a classical PyOD detector and its hyperparameters, and the fitted model scores incoming batches. We evaluate on two seasonal domains, hourly weather across five cities and British electricity demand, using injected anomalies as ground truth, and we report three findings. First, detection quality depends strongly on the column: columns with tight, predictable distributions (surface pressure, soil moisture) are detected reliably (F2 above 0.9), while skewed or noisy columns (precipitation, temperature in variable climates) are not. Second, an empirical cost model predicts per-column training time from data size, column count, and search budget, and matches measured times within a few percent, so overhead is predictable before deployment. Third, under identical selection and optimisation procedures, the classical methods outperform deep anomaly detection methods on both accuracy and cost on these low-dimensional columns. The approach is well suited to columns with stable, predictable distributions and less effective on noisy or irregular ones. We release the code, data and experiment scripts, so that the system can be deployed and the analysis reproduced and extended.

\end{abstract}

\section{Introduction}\label{sec:introduction}
Data-driven organisations collect data from many sources and must process, transform, and store it before it can support dashboards, analytics, and decisions~\cite{munappy2020datapipeline}. The most common arrangement is the ETL pipeline (Extract, Transform, Load): data is pulled from a source, cleaned and reshaped, and written to a warehouse where analysts and applications query it~\cite{vassiliadis2009etl}. For example, temperature measurements are extracted from a weather data provider and transformed into daily averages per location (to economise on storage and computation), which can later be loaded for downstream applications such as predictive tasks and data analytics. Quality checks before transformation are extremely important, because after transformation, quality checks that require the original data can no longer be applied.

Quality checks inside ETL pipelines are usually rule-based. An engineer writes constraints such as ``temperature must not be null'' or ``pressure must be between 870 and 1085 hPa.'' These catch obvious errors, but only the ones the engineer anticipated. Gradual sensor drift, unusual patterns, or values far outside the seasonal norm can pass every rule without raising an alert. Chu et al.~\cite{chu2016datacleaning} separate \emph{qualitative} problems (integrity-constraint violations) from \emph{quantitative} problems (statistically unusual but technically valid values); decision rules address the qualitative problems, not the quantitative problems.

\begin{figure}[tb!]
\begin{center}
\scalebox{0.74}{\begin{tikzpicture}[
  font=\small,
  stage/.style={rounded corners=4pt, draw, line width=0.9pt, align=center,
                minimum height=1.5cm, text width=1.8cm, inner sep=3pt, fill=gray!5},
  chk/.style={rounded corners=4pt, draw, line width=0.9pt, align=center,
              minimum height=1.5cm, text width=2.9cm, inner sep=3pt},
  flow/.style={-{Stealth[length=6pt,width=4pt]}, line width=1.1pt, gray!60},
]
\node[stage] (src) {Source\\[1pt]{\scriptsize API / sensors}};
\node[chk, draw=precision!80!black, fill=precision!7, right=1.2cm of src] (rule)
  {\textbf{Rule-based}\\\textbf{check}\\[1pt]{\scriptsize type, not-null,}\\{\scriptsize valid range}};
\node[chk, draw=recall!60!black, fill=recall!12, right=0.6cm of rule] (ml)
  {\textbf{Learning-based}\\\textbf{check}\\[1pt]{\scriptsize adaptive profiling,}\\{\scriptsize learned normal range}};
\node[draw=leidenblue!70, dashed, line width=1pt, rounded corners=7pt,
      inner sep=10pt, fit=(rule)(ml),
      label={[font=\small\bfseries, text=leidenblue]above:Extract}]
      (extract) {};
\node[stage, right=1.2cm of ml] (tf) {Transform\\[1pt]{\scriptsize dbt / SQL}};
\node[stage, right=0.6cm of tf] (load) {Load\\[1pt]{\scriptsize warehouse}};
\draw[flow] (src) -- (rule);
\draw[flow] (rule) -- (ml);
\draw[flow] (ml.east) -- (tf.west);
\draw[flow] (tf) -- (load);
\end{tikzpicture}
}

\vspace{3mm}
\begin{tikzpicture}
\begin{axis}[
  width=0.86\textwidth, height=5.4cm,
  xlabel={Time (one seasonal cycle)}, ylabel={Temperature (\textdegree C)},
  xmin=0, xmax=12, ymin=-12, ymax=40,
  xtick=\empty, ytick={-10,0,15,30},
  axis line style={gray!55}, tick align=outside,
  legend style={at={(0.5,1.03)}, anchor=south, legend columns=2, font=\scriptsize,
                draw=codeborder, fill=white, /tikz/every even column/.append style={column sep=6pt}},
  legend cell align=left, clip=true,
]
\addplot[name path=ruleup, draw=none, domain=0:12, samples=2, forget plot] {40};
\addplot[name path=rulelo, draw=none, domain=0:12, samples=2, forget plot] {-10};
\addplot[fill=colorgray!12, draw=none, forget plot] fill between[of=ruleup and rulelo];
\addplot[name path=mlup, draw=none, domain=0:12, samples=160, forget plot] {15+12*sin(30*x)+4};
\addplot[name path=mllo, draw=none, domain=0:12, samples=160, forget plot] {15+12*sin(30*x)-4};
\addplot[fill=recall!30, draw=none, forget plot] fill between[of=mlup and mllo];
\addplot[recall!65!black, line width=0.5pt, domain=0:12, samples=160, forget plot] {15+12*sin(30*x)+4};
\addplot[recall!65!black, line width=0.5pt, domain=0:12, samples=160, forget plot] {15+12*sin(30*x)-4};
\addlegendimage{area legend, fill=colorgray!12, draw=colorgray!45!black}
\addlegendentry{rule valid range}
\addlegendimage{area legend, fill=recall!30, draw=recall!65!black}
\addlegendentry{learned normal range}
\addplot[recall!70!black, line width=1.1pt, domain=0:12, samples=160] {15+12*sin(30*x)};
\addlegendentry{learned seasonal norm}
\draw[red!45, dashed, line width=0.6pt] (axis cs:3,5)   -- (axis cs:3,23.0);
\draw[red!45, dashed, line width=0.6pt] (axis cs:8,30)  -- (axis cs:8,8.6);
\draw[red!45, dashed, line width=0.6pt] (axis cs:10,-8) -- (axis cs:10,0.6);
\addplot[only marks, mark=*, mark size=1.1pt, draw=precision!70!black, fill=precision!55]
  coordinates {
    (0,15.5) (0.3,17.5) (0.6,18.0) (0.9,21.2) (1.2,20.8) (1.5,24.8)
    (1.8,23.2) (2.1,27.4) (2.4,25.0) (2.7,28.0) (3.15,25.8) (3.3,27.6)
    (3.6,24.2) (3.9,27.0) (4.2,23.5) (4.5,20.6) (4.8,24.3) (5.1,21.8)
    (5.4,18.0) (5.7,17.6) (6.0,13.4) (6.3,15.0) (6.6,10.2) (6.9,12.6)
    (7.2,6.8) (7.5,8.2) (7.8,4.2) (8.1,6.0) (8.4,2.4) (8.7,4.6)
    (9.0,1.5) (9.3,4.0) (9.6,2.0) (9.9,5.4) (10.2,3.6) (10.5,7.8)
    (10.8,5.2) (11.1,9.6) (11.4,8.0) (11.7,13.0) (12.0,14.8)
  };
\addlegendentry{normal data}
\addplot[only marks, mark=*, mark size=3.0pt, draw=red!80!black, fill=red]
  coordinates {(3,5) (8,30) (10,-8)};
\addlegendentry{anomaly}
\end{axis}
\end{tikzpicture}
\end{center}
\smallskip
\caption{Where learning-based checks help (illustrative). \textbf{Top:} both checks run inside the Extract stage, before Transform or Load, so anomalies are caught at the earliest point. \textbf{Bottom:} the wide grey band is the fixed rule range, which accepts almost every value; the narrow green band is the normal range learned from recent history and tracks the season. The three red anomalies sit inside the rule range but outside the learned band.}
\label{fig:intuition}
\end{figure}
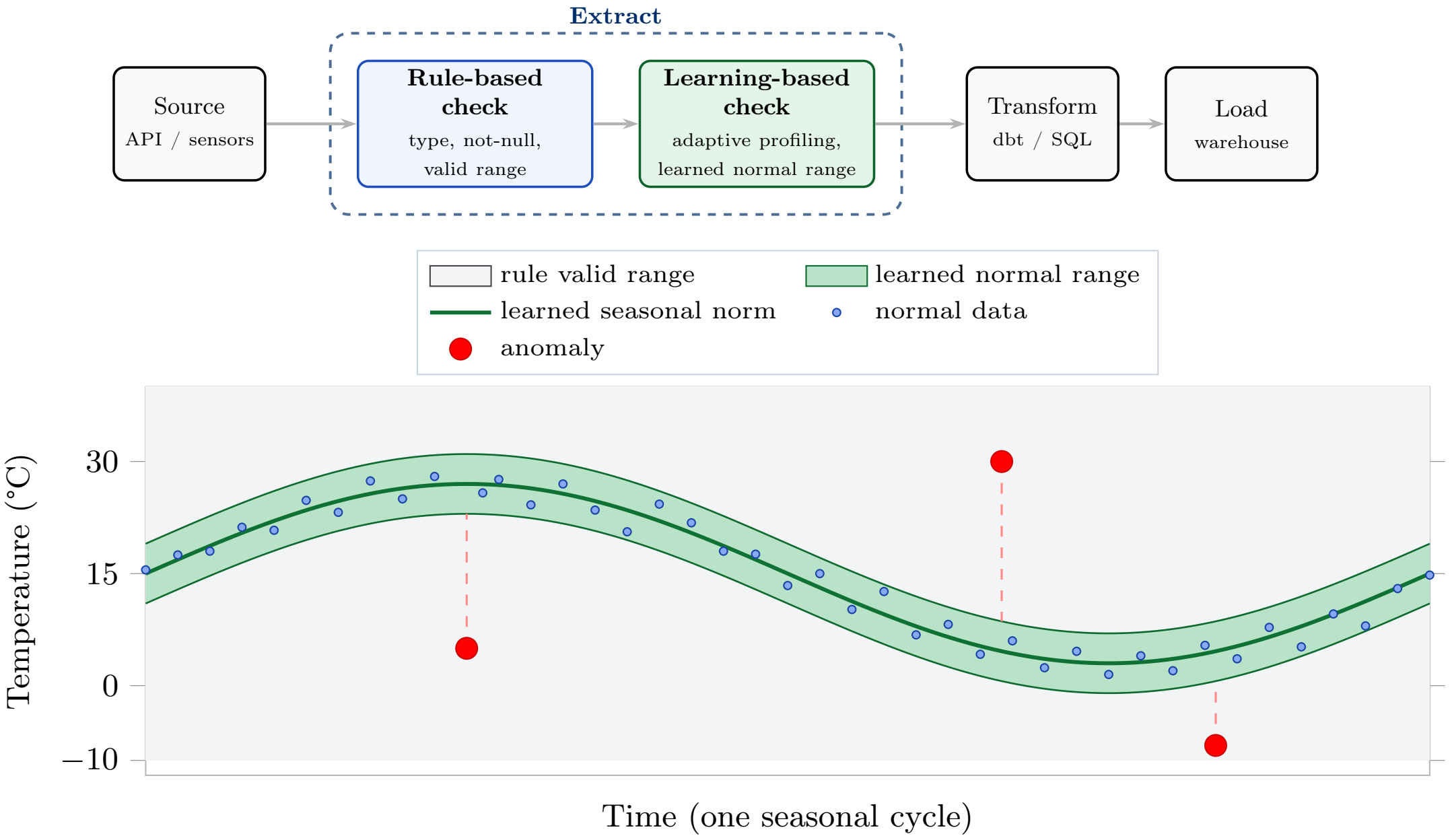

We investigate whether a machine-learning layer can address the second class, specifically within ETL pipelines. Instead of fixed rules, a model learns what normal data looks like from recent history and flags values that deviate from that learned pattern, for example a temperature reading that passes a valid-range check but sits far outside the recent seasonal norm. Figure~\ref{fig:intuition} gives the intuition: a fixed rule range accepts almost any value, whereas a narrow band learned from recent history tracks the season and flags the in-range outliers.

Both checks run inside the Extract stage, before any transformation or loading. This follows the \emph{shift-left} principle: validate as early as possible, ideally at ingestion~\cite{datakitchen2023shiftleft}. The argument is strongest when a later Transform step aggregates records: once a bad value is folded into a daily average or a running total it can no longer be isolated downstream. Recent work models validation timing as a design variable and argue that catching errors before they propagate is substantially cheaper than catching them later~\cite{karlas2025navigating,kothari2026earlyqa}, consistent with the broader data-centric view that quality should be a first-class concern across the pipeline~\cite{whang2023datacentric}.

Throughout, \textbf{adaptive data profiling} refers to a quality-check layer that trains a separate anomaly detector per column. It is adaptive in three senses: the algorithm is selected from the column's own data characteristics, each source trains its own model, and models can be retrained on a schedule as patterns change.

\paragraph{Contributions.} This paper makes five contributions.
\begin{enumerate}
  \item A per-column AutoML data-quality layer that adds learned anomaly detection at the ingestion stage of an ETL pipeline, configured through a single declarative schema and released as an open-source library.
  \item A controlled evaluation on two seasonal domains (weather across five cities and British electricity demand) that characterises where per-column detection succeeds and fails as a function of column distribution, shift magnitude, and anomaly rate.
  \item An empirical cost model that predicts per-column training time from data size, column count, and search budget, validated against measured times so practitioners can estimate overhead before deployment.
  \item An illustrative comparison of classical detectors against deep anomaly detection methods (in former work called: Neural HPO~\cite{komeili2026adaptive}) under an identical selection procedure, showing classical detectors are both more accurate and markedly cheaper on low-dimensional tabular columns within the limited search spaces considered here.
  \item Open, reusable artefacts: the profiler library, the pipeline, the experiment scripts, and the input data are released under an open-source (MIT) licence and run on AWS or locally, so the experiments replicate and the profiler can be reused or extended.
\end{enumerate}

\section{Background and Related Work}\label{sec:background}
\paragraph{Data quality and shift-left.} When data quality problems go undetected they propagate into every downstream system. Sculley et al.~\cite{sculley2015hidden} note that hidden technical debt in ML systems often originates in the data pipeline. The shift-left principle validates data as early as possible~\cite{datakitchen2023shiftleft}; detecting a problem at ingestion lets the record be reported upstream, excluded from aggregations, or filtered before it reaches consumers, and it avoids each consumer re-detecting the same defect. Acting early also improves downstream models: ActiveClean~\cite{krishnan2016activeclean} shows dirty data biases model parameters and that prioritising which records to clean gives better accuracy for a fixed cleaning budget, while HoloClean~\cite{rekatsinas2017holoclean} illustrates the move from rule-based to learning-based quality. In practice many teams still skip anomaly detection because of the engineering effort and domain expertise required~\cite{tu2023autovalidate}.

\paragraph{Unsupervised anomaly detection.} Unsupervised detectors identify unusual points without labelled data~\cite{chandola2009anomaly}: a model learns what normal looks like from history and scores new records by how well they fit. We use PyOD~\cite{zhao2019pyod}, which exposes many detectors behind one API. Across all models trained here the search drew from Isolation Forest~\cite{liu2008isolationforest}, Local Outlier Factor (LOF)~\cite{breunig2000lof}, ECOD~\cite{li2023ecod}, HBOS~\cite{goldstein2012histogram}, and COPOD~\cite{li2020copod}. Campos et al.~\cite{campos2016evaluation} show no single detector dominates across datasets, which motivates automated per-column selection.

\paragraph{AutoML and hyperparameter optimisation.} AutoML automates algorithm selection and hyperparameter optimisation, ensuring that building a model for a new dataset requires minimal manual tuning~\cite{baratchi2024automated,he2021automl}.
It typically does so by iteratively training different algorithm/hyperparameter combinations (configurations), and selecting the one that performs best. This requires a search space of relevant algorithms and hyperparameters, a search algorithm, and a performance evaluation mechanism that determines which configuration is best.
As the search algorithm, we use Optuna~\cite{akiba2019optuna}, whose default Tree-structured Parzen Estimator~\cite{bergstra2011hyperparameter} concentrates trials in promising regions; such guided search typically finds good configurations more efficiently than model-free methods (such as grid search).

\paragraph{Related work.}
In a recent case study on AutoML, preprocessing, and data quality for environmental time series data, the need for data quality checks was already highlighted~\cite{dallasta2026does}.
Gopa~\cite{gopa2025aiaugmentedetl} proposes ML-based quality assurance for ETL, but without per-column AutoML selection and retraining. Rule-based systems such as Deequ~\cite{schelter2018automating} check user-defined constraints and detect anomalies mainly on aggregate metrics (row count, completeness) over time, not unusual values inside individual records. Applying AutoML to anomaly detection is more complex than applying AutoML to supervised learning tasks, because there is no natural validation signal to optimise without labels; MetaOD~\cite{zhao2021metaod} addresses this with meta-learning that transfers detector performance across a benchmark collection. Our proposed method is more lightweight: a per-column Optuna search on each source's own recent history, the detectors are fitted without labels, but the search selects the configuration with the highest F2 against the injected anomalies, so the reported results are an upper bound on what a label-free selection would reach. Emmott et al.~\cite{emmott2013systematic} motivate controlled-anomaly benchmarks, which underpins our injection-based evaluation. On classical versus deep anomaly detection methods, ADBench~\cite{han2022adbench} evaluates 30 detectors on 57 datasets and finds no unsupervised detector is statistically best, with several deep methods worse than the classical methods; autoencoders also tend to reconstruct anomalies almost as well as normal points, so reconstruction error separates the classes poorly~\cite{gong2019memae}. Our comparison against deep anomaly detection methods (Section~\ref{sec:autonn_comparison}) is consistent with this on low-dimensional columns.

\section{System Design}\label{sec:systemdesign}
\begin{figure}[t]
  \centering
  \includegraphics[width=0.92\textwidth]{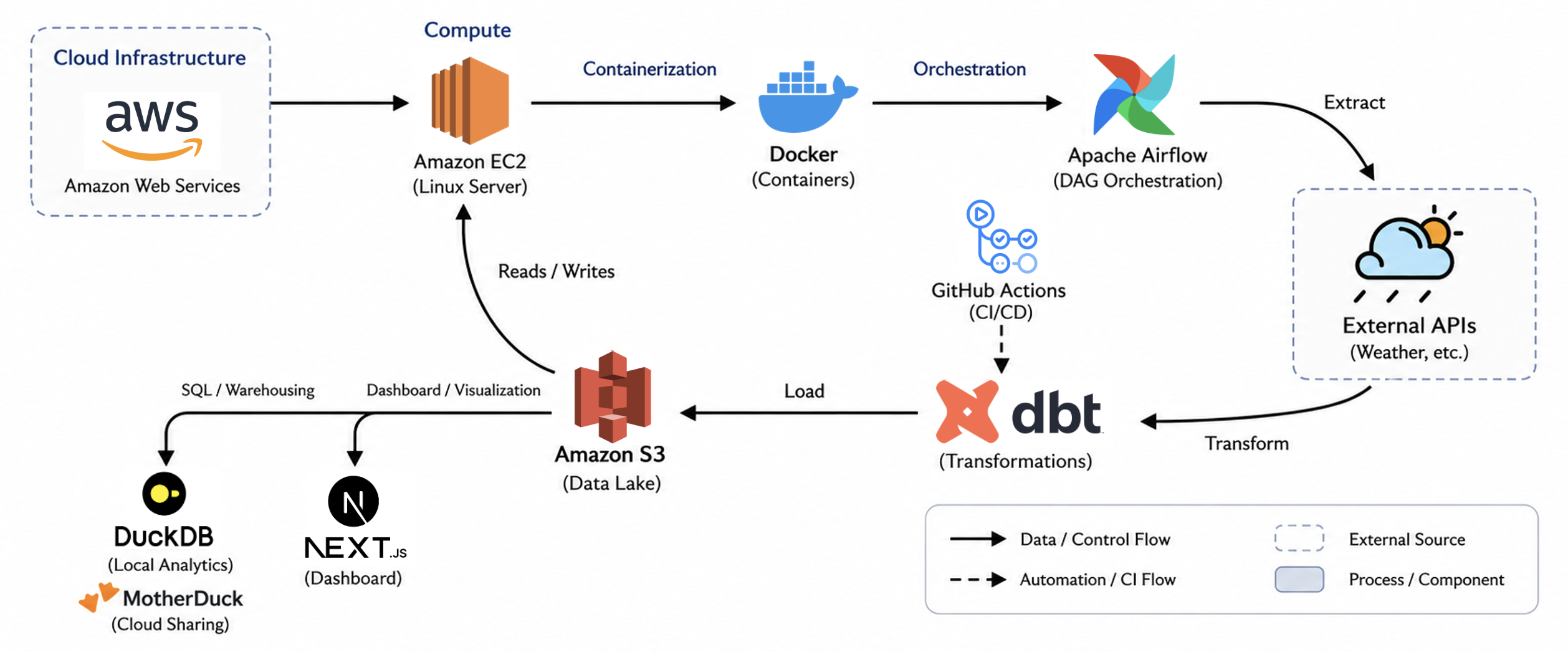}
  \smallskip
  \caption{System architecture. Airflow runs in Docker on an EC2 server and orchestrates Extract (weather APIs), Transform (dbt), and Load (S3). DuckDB/MotherDuck serves SQL analytics and a dashboard provides visualisation; GitHub Actions handles CI/CD. Solid arrows are data and control flow, dashed arrows are automation, and dashed boxes mark external sources.}
  \label{fig:workflow}
\end{figure}

We follow a build-and-evaluate approach. A complete ETL pipeline was deployed on AWS EC2 with Apache Airflow for orchestration, dbt for SQL transformations on a DuckDB/MotherDuck warehouse, and Amazon S3 as the data lake; Figure~\ref{fig:workflow} shows the tool integration.\footnote{Source code, system design, and experiment scripts: \url{https://github.com/kooroshkz/adaptive-data-profiling-etl}~\cite{repoetl2026}.} A custom Python library, the \emph{Adaptive Profiler}, is integrated at ingestion and adds two quality-check layers to each incoming batch, both declared in one YAML file (Listing~\ref{lst:yaml}).\footnote{Published as PyPI package \texttt{adaptive-profiler}: \url{https://pypi.org/project/adaptive-profiler/}~\cite{repoadaptiveprofiler2026}.} In the extended Airflow DAG, a detection task is inserted after each ingestion task and before the dbt transformation; the original tasks are unchanged. In the weather example of Section~\ref{sec:expsetup}, each city has its own ingestion task and therefore its own detection task.

The first layer is \textbf{rule-based}: each column declares a type, a valid range, and a not-null constraint, forming a data contract that dbt also enforces at the transform layer. These checks are fast and transparent but limited: a rule such as \texttt{range: [-10, 60]} for temperature will not catch an anomaly such as a 0\,\textdegree C reading when every recent reading was above 25\,\textdegree C.

The second layer is \textbf{ML-based}. For any column marked \texttt{automl: true}, a detector is trained on recent history and flags values outside its learned distribution even when they pass all rules. 
In \emph{training mode} Optuna selects a detector and hyperparameters per column, and models are saved to the model store (a local directory by default, or S3) keyed by column and data source (column and city in the weather example), so each source gets a model tuned to its own patterns. 
In \emph{scoring mode} the profiler loads the saved model and scores new rows, emitting a long-format frame with one row per (timestamp, column) holding the anomaly score, a binary flag, and any rule violations. 
Failures are reported in the output rather than raised, so the pipeline keeps running.

\begin{lstlisting}[float=t,xleftmargin=0.1\textwidth, xrightmargin=0.1\textwidth,language=yaml, caption={Example \texttt{profiling\_schema.yml}. Each column declares a type and rule checks, and optionally enables AutoML. Per-column model, hyperparameter and threshold overrides, and a global window size, are also supported.}, label={lst:yaml}]
training:
  n_trials: 25
  window_size: 5000     # train on the most recent 5000 rows

columns:
  temperature_2m:
    type: float
    automl: true        # AutoML anomaly detection enabled
    checks:
      not_null: true
      range: [-10, 60]

  surface_pressure:
    type: float
    automl: true
    model: LOF          # pin algorithm and skip the Optuna search
    hyperparameters:
      n_neighbors: 20
    flag_threshold: 0.42
    checks:
      not_null: true
      range: [870, 1085]

  precipitation:
    type: float
    automl: false       # rule checks only for this column
    checks:
      not_null: true
      range: [0, 300]
\end{lstlisting}

Each column names its type and rule checks; \texttt{automl: true} enables ML detection, and optional keys pin the detector, its hyperparameters, or the flag threshold. The global \texttt{training} block sets the Optuna trial budget and the size of the recent-history window used for training. The system is designed in such a way that it can be easily deployed on other systems, using Docker.

\section{Experimental Setup}\label{sec:expsetup}
\paragraph{Datasets.}
We demonstrate the system using data from two real-world data sources: hourly weather and British electricity demand. Both sources publish periodically updated data that can be ingested by Apache Airflow. Weather is the main evaluation: five cities with six columns each, where the detector sees only the raw column values. Electricity demand is added to test whether the findings carry over to a second domain with a harder, non-stationary signal that needs seasonality-adjusted features (described below); it is also where we run the overridden configuration and the sweep over anomaly rate and shift magnitude.

\paragraph{Weather dataset.} We ingest hourly weather from the Open-Meteo API~\cite{openmeteo2022} for five cities (Amsterdam, New York, London, Paris, Tokyo). Each hourly record holds temperature, apparent temperature, precipitation, surface pressure, soil temperature, and soil moisture; each city has 20\,352 records, stored as Parquet (locally by default, or on S3). We selected this domain because many businesses ingest it for planning and prediction.

\paragraph{Electricity demand dataset.} We utilise data regarding British national electricity demand from the Elexon BMRS Insights API~\cite{elexonbmrs2026}, with two columns: initial demand outturn (INDO) and initial transmission-system demand outturn (ITSDO). For the non-stationary demand series, detection uses seasonality-adjusted contextual features (robust hour-of-day $z$-score and lagged differences) derived from the same single column, so it remains a univariate detector. For the weather columns the detector receives the raw column value only, with no time-derived features, so the learned normal range is a global one rather than the season-following band drawn in Figure~\ref{fig:intuition}.

\paragraph{Scope of the evaluation.} Our objective is to evaluate a new ETL layer rather than to obtain results for a specific dataset. An ETL data contract is declared per column, and the profiler adds a learned check at the same granularity and at the same pipeline stage, so it applies to any column a contract already covers. This is also the one stage where per-column reasoning is still available: after the joins and aggregations of the Transform stage, a value depends on many source records rather than one. What is specific to our data is the evidence on which columns benefit, which we state throughout as holding for the two seasonal domains evaluated here. Within them we vary distribution shape rather than source domain: eight distinct columns, evaluated as 32 detection tasks, spanning tight, bounded, seasonal, zero-inflated and non-stationary distributions. Categorical and text columns, and checks spanning several columns, lie outside this evaluation.

\paragraph{Anomaly injection.} We shift one column's value by a controlled amount in a random subset of records, and treat those records as ground truth. For weather we inject anomalies into about 0.36\% of the records of each column (for example 74 for Amsterdam temperature; the count varies per column) with signed shifts of 5 to 15\% of the value. For electricity we inject 182 anomalies in total (103 in INDO and 79 in ITSDO, about 2.5\%) with shifts of 50 to 100\% of the value. These are moderate point shifts, not extreme spikes, which makes the task harder than a typical upstream failure.

\paragraph{Metrics.} We report precision, recall, F1, and F2. F2 weights recall twice as heavily as precision, reflecting that a missed anomaly silently corrupts downstream data while a false alarm costs only a manual review.

\paragraph{Model and hyperparameter selection.} We employ for each column Optuna with 25 trials to select the detector and its hyperparameters. The detectors themselves are unsupervised: they are fitted on the column values without labels. The selection, however, is supervised: Optuna maximises F2 against the injected anomalies on a validation split. The reported results are therefore an upper bound on what a fully label-free selection would reach. In the experiments, each city's 20\,352 rows are split 70/30 into training and validation data; the \texttt{window\_size} in Listing~\ref{lst:yaml} is the library setting for deployment and is not used in the experiments. Appendix~\ref{app:searchspace} shows the search space per detector. The manual-override runs (Section~\ref{sec:experiments}, Appendix~\ref{app:threshold}) in addition set the detector or the threshold by hand, to simulate an informed engineer.

\paragraph{Classical detectors vs. deep anomaly detection methods.} To test the choice of classical detectors over deep anomaly detection methods, we run both on the same data, preprocessing, and selection procedure; only the search space differs. Optuna selects among Isolation Forest, LOF, ECOD, HBOS, and COPOD (25 trials). For the deep anomaly detectors, Optuna searches two PyTorch autoencoders, a plain Autoencoder (AE) and a Variational Autoencoder (VAE), also with 25 trials. We restrict the deep search space to autoencoders because they are the standard deep learning approach to unsupervised anomaly detection~\cite{pang2022deeplearning}: trained to reconstruct normal data, they flag points they reconstruct poorly. Optuna searches hidden-layer count, width, activation, learning rate, epochs, and batch size.

\section{Results}\label{sec:experiments}
We demonstrate the system along three different axes: 
(1)~detection effectiveness, (2)~a cost model for the search time, and (3)~AutoML over classical methods versus AutoML over deep anomaly detection methods.

\subsection{Experiment 1: Detection Effectiveness}
In the first experiment, we verify how effective the detectors selected by the profiler are at identifying the injected anomalies. Since we injected the anomalies ourselves, we know for each data point whether it is an anomaly or not.

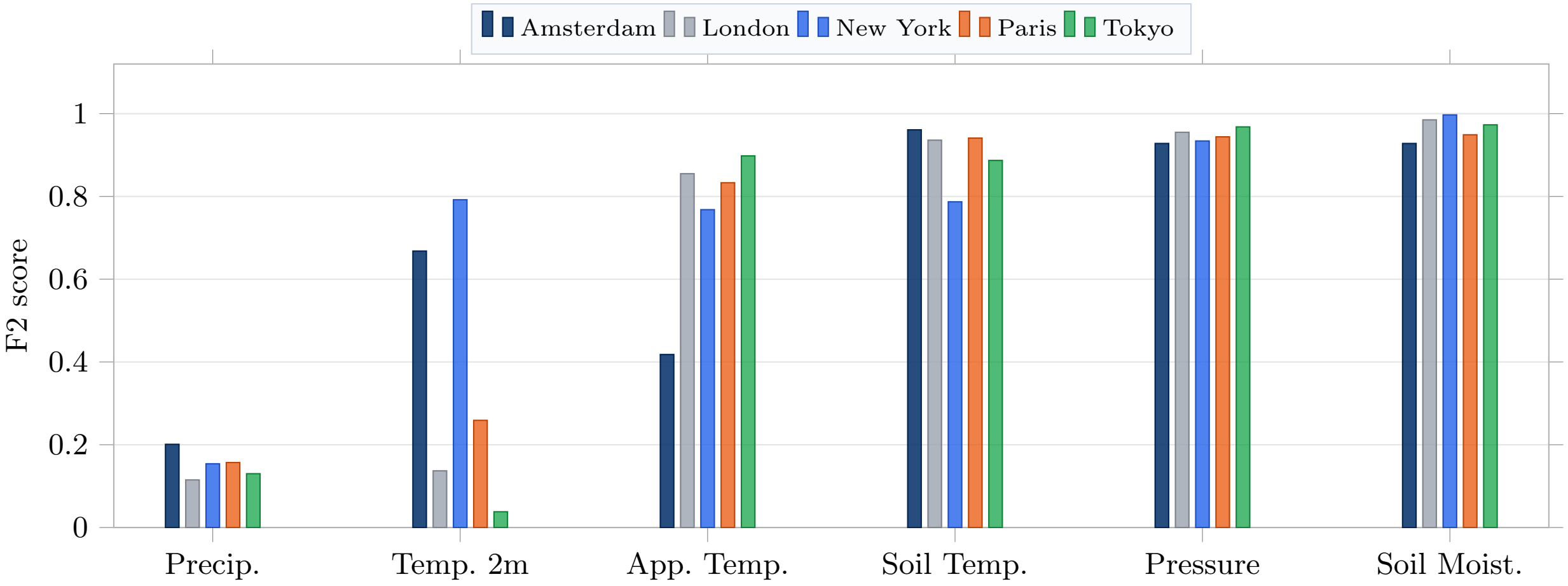
\begin{figure}[tb!]
\begin{center}
\begin{tikzpicture}
\begin{axis}[
  ybar,
  width=\textwidth, height=6.4cm,
  bar width=4pt,
  ymin=0, ymax=1.12,
  ylabel={F2 score},
  symbolic x coords={{Precip.},{Temp. 2m},{App. Temp.},{Soil Temp.},{Pressure},{Soil Moist.}},
  xtick=data, xticklabel style={font=\small},
  legend style={at={(0.5,1.02)}, anchor=south, font=\scriptsize, legend columns=5,
                draw=codeborder, fill=codebg},
  legend cell align=left, enlarge x limits=0.08, tick align=outside,
  axis line style={draw=gray!60}, ymajorgrids=true, major grid style={draw=gray!20},
  ytick={0,0.2,0.4,0.6,0.8,1.0}, yticklabel={\pgfmathprintnumber[fixed,precision=1]{\tick}},
]
\addplot[fill=leidenblue, fill opacity=0.85, draw=leidenblue!80!black]
  coordinates {({Precip.},0.201) ({Temp. 2m},0.668) ({App. Temp.},0.418)
               ({Soil Temp.},0.961) ({Pressure},0.928) ({Soil Moist.},0.928)};
\addplot[fill=colorgray, fill opacity=0.80, draw=colorgray!80!black]
  coordinates {({Precip.},0.115) ({Temp. 2m},0.137) ({App. Temp.},0.855)
               ({Soil Temp.},0.936) ({Pressure},0.955) ({Soil Moist.},0.985)};
\addplot[fill=precision, fill opacity=0.80, draw=precision!80!black]
  coordinates {({Precip.},0.154) ({Temp. 2m},0.792) ({App. Temp.},0.768)
               ({Soil Temp.},0.787) ({Pressure},0.934) ({Soil Moist.},0.997)};
\addplot[fill=f1color, fill opacity=0.75, draw=f1color!80!black]
  coordinates {({Precip.},0.157) ({Temp. 2m},0.259) ({App. Temp.},0.833)
               ({Soil Temp.},0.941) ({Pressure},0.944) ({Soil Moist.},0.949)};
\addplot[fill=recall, fill opacity=0.75, draw=recall!80!black]
  coordinates {({Precip.},0.130) ({Temp. 2m},0.038) ({App. Temp.},0.898)
               ({Soil Temp.},0.887) ({Pressure},0.968) ({Soil Moist.},0.973)};
\legend{Amsterdam, London, {New York}, Paris, Tokyo}
\end{axis}
\end{tikzpicture}
\end{center}
\smallskip
\caption{F2 across all five cities and six columns, ordered by mean F2. Precipitation is consistently low. Apparent temperature and temperature vary by city. Soil and pressure columns are high in almost every city (lowest: New York soil temperature, 0.787), making them the strongest candidates for adaptive profiling.}
\label{fig:multicity_full}
\end{figure}

We first compare the learned check with the rule-based checks. Every injected anomaly stays within its column's valid range, so the rule-based checks catch none of them, in any column or city. Every anomaly that the learned check flags is therefore one that the existing checks miss. For Amsterdam temperature, for example, the rule range $[-10,60]$\,\textdegree C admits all 74 injected anomalies, whereas the learned check detects 53 of them (recall 71.6\%). Across all 30 trained models (5 cities $\times$ 6 columns), Optuna selected LOF in 80\% of cases and ECOD for surface pressure in 4 of 5 cities (Paris used HBOS). Figure~\ref{fig:multicity_full} reports F2 for every city and column, ordered by mean F2.

\begin{figure}[tb!]
  \centering
  \includegraphics[width=0.9\textwidth]{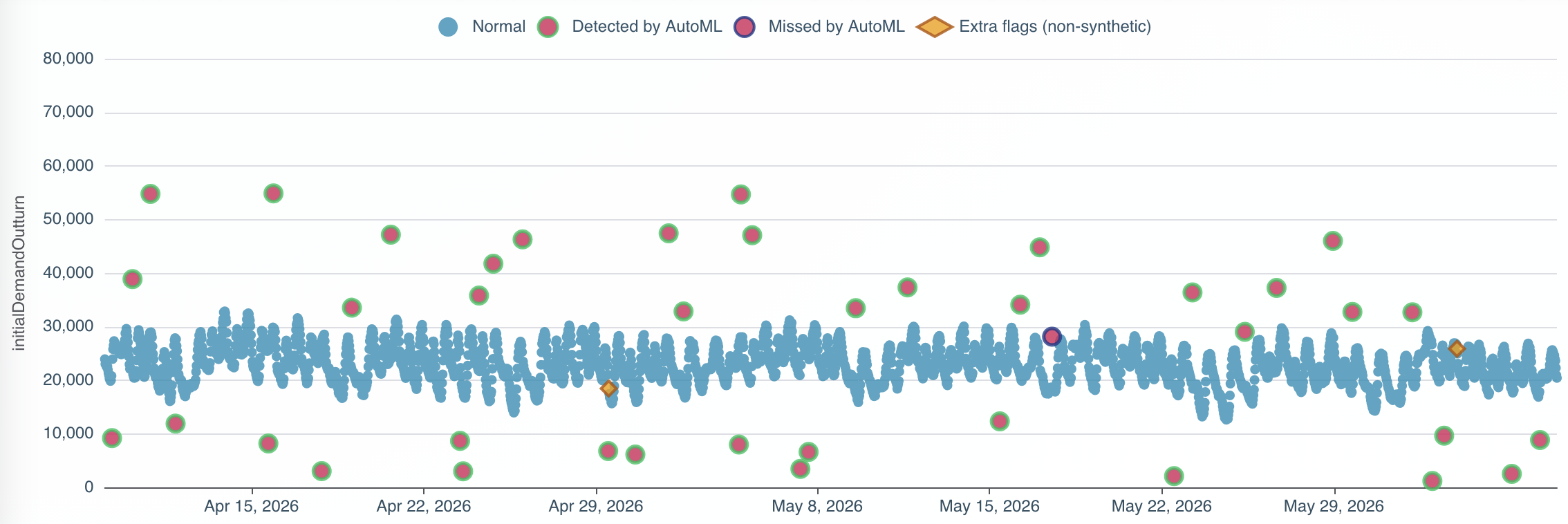}
  \smallskip
  \caption{Detection overlay for INDO. Green rings are detected synthetic anomalies, purple rings are missed, orange diamonds are extra flags on non-synthetic records (22 flags, 0.30\% FP rate). The overridden HBOS model catches 99 of 103.}
  \label{fig:elec_indo_scatter}
\end{figure}

\paragraph{Generalisation to electricity demand.} We ran the profiler twice on the demand data: a default run, in which the \emph{adaptive profiler} selects each detector and its hyperparameters automatically, and an overridden run, in which we set the detector and its hyperparameters per column by hand in the data contract, simulating a data engineer refining the detector. For INDO we set HBOS with \texttt{contamination} $=0.0178$, \texttt{n\_bins} $=5$, \texttt{alpha} $=0.0445$ and \texttt{tol} $=0.878$; for ITSDO we set ECOD with \texttt{contamination} $=0.0112$. Table~\ref{tab:elec_before_after} shows the effect. The overridden run reaches an F2 score of 0.929 (INDO) and 0.902 (ITSDO), in line with the strongest weather columns, using tail- and density-based detectors (HBOS, ECOD). The overridden INDO model catches 99 of 103 injected anomalies (Figure~\ref{fig:elec_indo_scatter}); the few misses cluster near a seasonal decline where local contrast is reduced.

\begin{table}[tb!]
\centering
\caption{F2 and recall before and after overriding on British electricity demand. Overriding cut the false-positive rate to 0.30\% (INDO) and 0.15\% (ITSDO) while improving F2.}
\label{tab:elec_before_after}
\smallskip
{\footnotesize
\setlength{\tabcolsep}{5pt}
\begin{tabular}{@{}l rr rr@{}}
\toprule
Column & \multicolumn{2}{c}{Default (AutoML)} & \multicolumn{2}{c}{Manual Override} \\
\cmidrule(lr){2-3}\cmidrule(lr){4-5}
 & Model / F2 & Recall & Model / F2 & Recall \\
\midrule
INDO  & IForest / 0.769 & 0.835 & HBOS / 0.929 & 0.961 \\
ITSDO & IForest / 0.788 & 0.924 & ECOD / 0.902 & 0.911 \\
\bottomrule
\end{tabular}}
\end{table}

\begin{table}[H]
\caption{Recall on electricity demand. Rate is the fraction of records into which anomalies are injected, and shift magnitude is how far each injected value is moved, as a percentage of its original value and with random sign. Each cell is the percentage of injected anomalies that the model flags (recall of the injected ground truth), averaged over three injection seeds. Detection strengthens with shift magnitude and peaks at intermediate anomaly rates (5 to 10\%).\label{tab:sensitivity}}

\definecolor{heat}{RGB}{38,92,160}
\newcommand{\hm}[1]{\cellcolor{heat!\fpeval{round(max(0,min(1,(#1-45)/50))*22,1)}}#1}
\smallskip
\centering\footnotesize
\setlength{\tabcolsep}{5pt}
\renewcommand{\arraystretch}{1.15}
\begin{tabular}{@{}l ccccc@{}}
\multicolumn{6}{c}{\textbf{INDO} recall (\%)}\\
\toprule
& \multicolumn{5}{c}{Shift magnitude}\\
\cmidrule(l){2-6}
Rate & 10\% & 20\% & 30\% & 40\% & 50\% \\
\midrule
1\%  & \hm{49} & \hm{63} & \hm{78} & \hm{84} & \hm{86} \\
2\%  & \hm{57} & \hm{77} & \hm{82} & \hm{85} & \hm{90} \\
5\%  & \hm{66} & \hm{83} & \hm{92} & \hm{91} & \hm{94} \\
10\% & \hm{60} & \hm{84} & \hm{91} & \hm{88} & \hm{93} \\
20\% & \hm{49} & \hm{65} & \hm{74} & \hm{78} & \hm{81} \\
\bottomrule
\end{tabular}
\hspace{1.2cm}
\begin{tabular}{@{}l ccccc@{}}
\multicolumn{6}{c}{\textbf{ITSDO} recall (\%)}\\
\toprule
& \multicolumn{5}{c}{Shift magnitude}\\
\cmidrule(l){2-6}
Rate & 10\% & 20\% & 30\% & 40\% & 50\% \\
\midrule
1\%  & \hm{48} & \hm{73} & \hm{74} & \hm{87} & \hm{93} \\
2\%  & \hm{53} & \hm{81} & \hm{86} & \hm{88} & \hm{91} \\
5\%  & \hm{71} & \hm{85} & \hm{90} & \hm{95} & \hm{90} \\
10\% & \hm{62} & \hm{85} & \hm{91} & \hm{93} & \hm{90} \\
20\% & \hm{48} & \hm{65} & \hm{74} & \hm{78} & \hm{80} \\
\bottomrule
\end{tabular}
\end{table}

We perform a parameter sweep over anomaly rates from 1\% to 20\% and shift magnitudes from 10\% to 50\%. Table~\ref{tab:sensitivity} shows the full grid of results. We use three injection seeds per cell. The result shows two effects. Shift magnitude is the dominant driver: recall rises from roughly one half at a 10\% shift to 78 to 95\% by 40 to 50\%. The anomaly rate has a sweet spot near 5 to 10\%: at 1\% there are too few positives to calibrate against, and at 20\% the injected anomalies contaminate the distribution the model treats as normal, pulling the learned band toward them.

\subsection{Experiment 2: Overhead and Scaling}
We analyse the computational overhead that the profiler adds to the pipeline. We investigate how its training time grows with the number of rows, the number of profiled columns, and the Optuna trial budget, and whether that time can be predicted from a small sample before deployment. We first fit a cost model over all benchmark runs, then compare how the individual detectors scale, and finally test how accurately the model projects the full-scale training time. All benchmark runs use the Amsterdam weather data with the same six columns as in Experiment~1, and run on an Apple Silicon M3 Max computer. The projection test at the end of this section uses the surface pressure column.

We express cost as wall-clock training time, since cloud clusters are rented per unit time. A built-in tool benchmarks training across about 90 configurations varying data size, column count, and trial budget, and fits an empirical cost model. Inspired by power-law scaling in ML~\cite{pmlr-v235-bordelon24a,kaplan2020scalinglawsneurallanguage}, where each factor carries its own exponent, we fit
\[
T(n,m,k) = \alpha \cdot n^{\beta} \cdot m^{\delta} \cdot k^{\gamma},
\]
with $n$ rows, $m$ profiled columns, and $k$ Optuna trials (Table~\ref{tab:scaling_params}). We treat this as an empirical cost model, not a derived law. The four-parameter fit explains about 86\% of the variance in measured times. Hardware affects the constant $\alpha$; the exponents reflect the algorithms and data structure. Because each column trains its own model, cost grows roughly linearly in $m$ ($\delta \to 1$), whereas a single shared model over $m$ features would give $\delta \to 0$.

\begin{table}[tb!]
\centering
\caption{Inputs and fitted parameters. Values are calibrated to the benchmark setup and should be re-fitted for substantially different data or hardware.}
\label{tab:scaling_params}
\smallskip
{\footnotesize
\begin{tabularx}{\linewidth}{@{}llXl@{}}
\toprule
Symbol & Name & Definition & Range \\
\midrule
$n$ & Rows & records used for training & $\ge 1$ \\
$m$ & Columns & \texttt{automl: true} features & $\ge 1$ \\
$k$ & Trials & configurations Optuna tries & $\ge 1$ \\
$\alpha$ & Constant & per-fit baseline cost (hardware, data) & $>0$ \\
$\beta$ & Row exp. & growth with rows & 0.3 to 1.2 \\
$\delta$ & Column exp. & growth with columns & 0 to 1 \\
$\gamma$ & Trial exp. & growth with trials & $\approx 1$ \\
\bottomrule
\end{tabularx}}
\end{table}

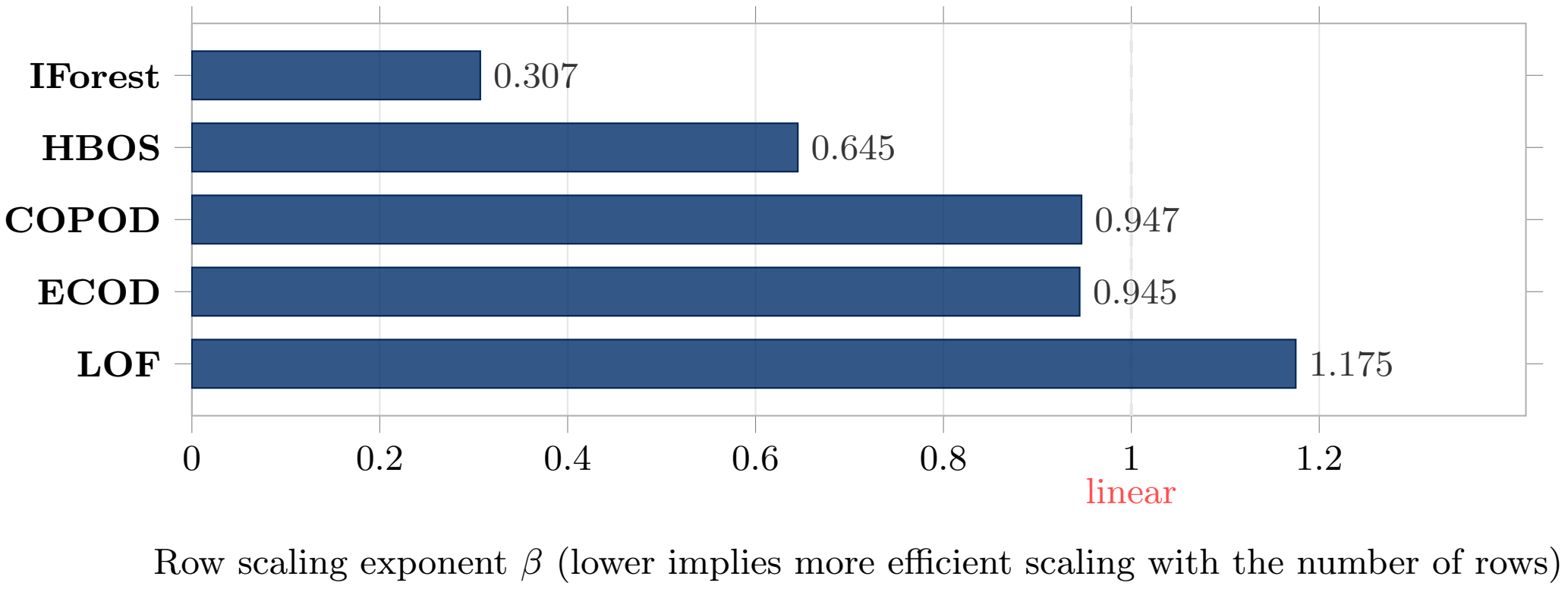
\begin{figure}[tb!]
\begin{center}
\begin{tikzpicture}
\begin{axis}[
  xbar, width=0.8\textwidth, height=5cm, bar width=12pt,
  xmin=0, xmax=1.42, xlabel={Row scaling exponent $\beta$ (lower implies more efficient scaling with the number of rows)},
  symbolic y coords={LOF, ECOD, COPOD, HBOS, IForest}, ytick=data,
  yticklabel style={font=\small\bfseries}, tick align=outside,
  axis line style={draw=gray!60}, xmajorgrids=true, major grid style={draw=gray!20},
  xtick={0,0.2,0.4,0.6,0.8,1.0,1.2}, enlarge y limits=0.18,
  nodes near coords, nodes near coords style={font=\small, /pgf/number format/.cd, fixed, precision=3},
  extra x ticks={1.0},
  extra x tick style={grid=major, grid style={dashed, red!60, line width=0.8pt},
    tick style={draw=none}, xticklabel={\small linear}, xticklabel style={red!70, yshift=-8pt}},
]
\addplot[xbar, fill=leidenblue, fill opacity=0.80, draw=leidenblue!80!black] coordinates {
  (1.175,LOF) (0.945,ECOD) (0.947,COPOD) (0.645,HBOS) (0.307,IForest)};
\end{axis}
\end{tikzpicture}
\end{center}
\smallskip
\caption{Fitted row scaling exponent $\beta$ per detector from about 90 benchmark runs. LOF is the only super-linear detector; Isolation Forest is the most scalable.}
\label{fig:beta_chart}
\end{figure}

The row exponent $\beta$ governs how time grows with data size and depends strongly on the detector: 0.307 for Isolation Forest (sub-linear; doubling the data costs $1.24\times$) up to 1.175 for LOF (super-linear; $2.26\times$), as shown in Figure~\ref{fig:beta_chart}. Each per-detector fit matches the measured times closely (92\% of the variance for Isolation Forest, above 99\% for ECOD, COPOD, and LOF). Algorithm choice therefore determines scaling more than data size alone.

\paragraph{Projection accuracy.} The model is useful only if its estimate is close to reality. On surface pressure (ECOD, $n_{\mathrm{full}}=20{,}352$, $k=25$) we fit the cost model on a fraction of the rows and extrapolate to full scale (Table~\ref{tab:projection_pressure}). The estimate is within 8.9\% of the measured time from only a quarter of the data and within 0.5\% once three quarters are seen, so a practitioner can calibrate on roughly half the target data and trust the projection to within a few percent.

\begin{table}[tb!]
\caption{Projected versus measured full-scale search time for surface pressure as the tool is calibrated on an increasing fraction of the data. Error shrinks as the extrapolation reach falls. Times are for a single fit of the selected ECOD model, not the full 25-trial search reported in Appendix~\ref{app:autonn}, and $\beta$ is fitted on this column alone, so it differs from the per-detector value in Figure~\ref{fig:beta_chart}.}
\label{tab:projection_pressure}
\smallskip
\centering\footnotesize
\setlength{\tabcolsep}{6pt}
\begin{tabular}{@{}l r r r r r@{}}
\toprule
Data & Rows & $\beta$ & Predicted & Actual & Error \\
\midrule
25\%  &  5\,088  & 1.09 & 0.073\,s & 0.067\,s & 8.9\% \\
50\%  & 10\,176 & 1.05 & 0.069\,s & 0.067\,s & 3.0\% \\
75\%  & 15\,264 & 1.02 & 0.067\,s & 0.067\,s & 0.5\% \\
100\% & 20\,352 & 1.03 & 0.067\,s & 0.067\,s & 0.5\% \\
\bottomrule
\end{tabular}
\end{table}

\subsection{Experiment 3: AutoML over Classical vs.\ Deep Anomaly Detection Methods}
\label{sec:autonn_comparison}
\begin{figure}[tb!]
\begin{center}
\begin{tikzpicture}
\begin{axis}[
  width=0.82\textwidth, height=6cm,
  xlabel={F2 score}, ylabel={Search time (s)},
  xmin=-0.02, xmax=1.08, ymin=0, ymax=46,
  xtick={0,0.2,0.4,0.6,0.8,1.0}, ytick={0,10,20,30,40},
  tick align=outside, axis line style={draw=gray!60},
  ymajorgrids=true, xmajorgrids=true, major grid style={draw=gray!15},
  legend style={at={(0.98,0.98)}, anchor=north east, font=\small, draw=codeborder, fill=codebg},
  legend cell align=left,
]
\addplot[only marks, mark=*, mark size=2.4pt,
  mark options={fill=leidenblue, fill opacity=0.65, draw=leidenblue}]
  coordinates {
    (0.418,1.5)(0.201,7.0)(0.928,1.4)(0.961,1.4)(0.928,1.1)(0.668,2.6)
    (0.855,1.4)(0.115,7.5)(0.985,1.4)(0.936,1.4)(0.955,1.1)(0.137,4.3)
    (0.768,2.6)(0.154,8.0)(0.997,1.4)(0.787,1.5)(0.934,1.1)(0.792,4.5)
    (0.833,1.4)(0.157,7.7)(0.949,4.3)(0.941,1.4)(0.944,1.1)(0.259,5.1)
    (0.898,1.4)(0.130,7.8)(0.973,1.4)(0.887,1.4)(0.968,1.1)(0.038,2.4)};
\addlegendentry{Classical}
\addplot[only marks, mark=square*, mark size=2.2pt,
  mark options={fill=colorgray, fill opacity=0.65, draw=colorgray!80!black}]
  coordinates {
    (0.006,25.9)(0.000,27.8)(0.174,20.5)(0.044,20.3)(0.882,31.6)(0.027,40.1)
    (0.024,20.1)(0.014,25.5)(0.044,28.6)(0.021,18.3)(0.935,32.6)(0.010,18.6)
    (0.000,34.5)(0.016,23.9)(0.029,22.6)(0.043,21.2)(0.942,25.6)(0.022,20.7)
    (0.012,27.7)(0.022,29.2)(0.030,42.1)(0.041,19.6)(0.676,37.1)(0.012,17.9)
    (0.024,29.0)(0.013,19.9)(0.042,36.8)(0.076,18.8)(0.789,28.9)(0.027,35.2)};
\addlegendentry{AE/VAE}
\addplot[only marks, mark=diamond*, mark size=5pt,
  mark options={fill=leidenblue, draw=leidenblue!70!black}] coordinates {(0.683,2.92)};
\addplot[only marks, mark=diamond*, mark size=5pt,
  mark options={fill=colorgray!85!black, draw=gray!60!black}] coordinates {(0.167,26.69)};
\end{axis}
\end{tikzpicture}
\end{center}
\smallskip
\caption{F2 versus search time for all 30 models per approach. Classical models cluster bottom-right (high F2, low time); most AE/VAE models sit top-left. Deep methods are competitive only on surface pressure, whose near-Gaussian distribution makes reconstruction error a usable score, yet they remain more than $20\times$ slower. Diamonds mark the means.}
\label{fig:autonn_compare}
\end{figure}
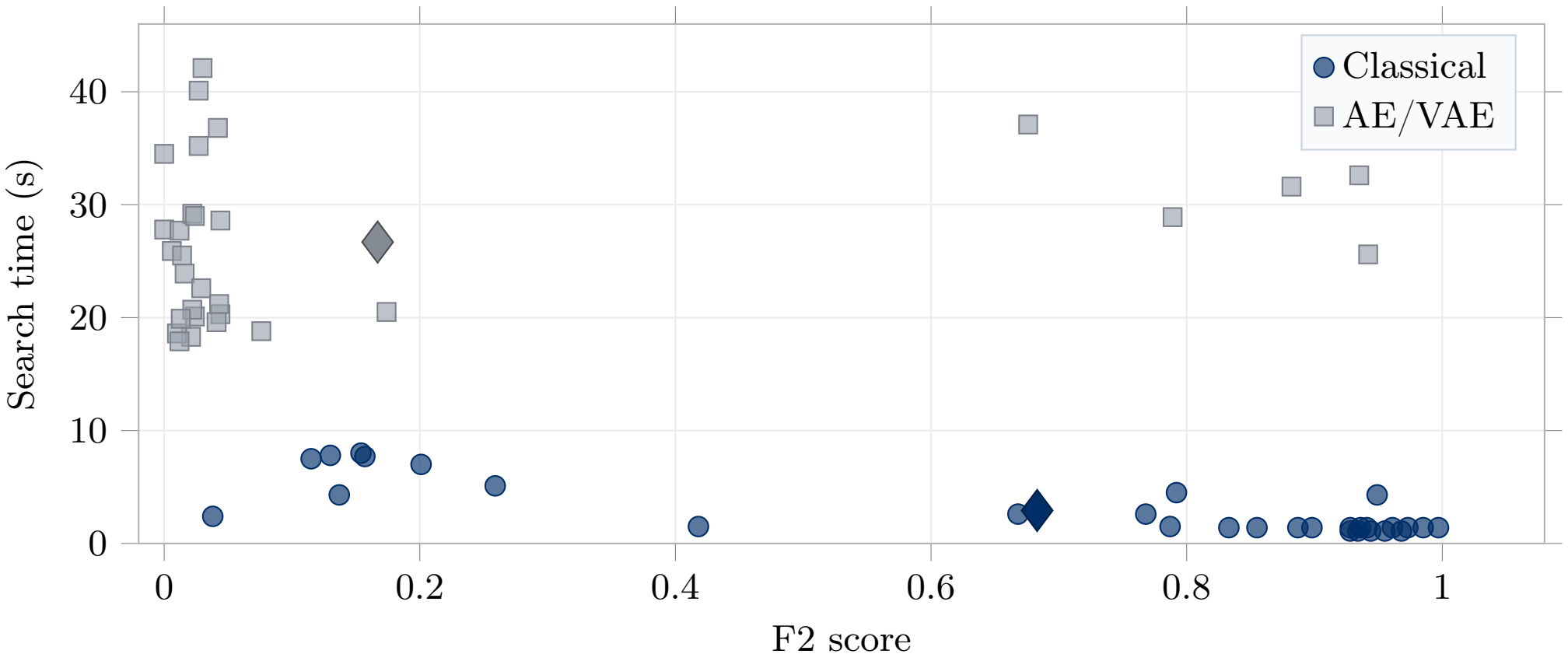

In this third experiment, we compare AutoML over deep anomaly detection methods with AutoML over classical methods, in terms of detection performance and search time. Both conditions use the same Optuna search, preprocessing, F2-based selection objective, and budget of 25 trials per column; they differ only in what the search can choose from. For the classical methods, Optuna selects one of the five classical PyOD detectors and its hyperparameters. For the deep anomaly detection methods, Optuna selects the architecture and training settings of a PyTorch autoencoder (AE or VAE). We run both on the weather data (5 cities $\times$ 6 columns) and measure detection quality (F2, recall, precision) and the total search time per column, on the same Apple Silicon M3 Max computer as in Experiment~2. Table~\ref{tab:autonn_summary} reports the mean of each measure per approach. Figure~\ref{fig:autonn_compare} shows every trained model as one point, with F2 on the horizontal axis and search time on the vertical axis, so points towards the bottom right are both more accurate and cheaper.

Under the identical selection procedure, AutoML over classical methods scored higher in 29 of 30 univariate cases and won by more than 0.02 F2 in 27 of them (per-city breakdown in Appendix~\ref{app:autonn}). 
Overall, the classical methods reach 4.1 times the mean F2 at about one ninth of the search cost. AutoML over deep anomaly detection methods is competitive only on surface pressure; on every other column its F2 stays below 0.2. This is possibly because of the small autoencoders (1 to 3 hidden layers, width at most 16) on low-dimensional tabular columns; these results do not necessarily generalise to models with more parameters, a more extensive search space, or for high-dimensional data.

\begin{table}[tb!]
\centering
\caption{AutoML over classical methods vs.\ AutoML over deep anomaly detection methods across 5 cities $\times$ 6 columns.}
\label{tab:autonn_summary}
\smallskip
\begin{tabular}{@{}lcc@{}}
\toprule
Metric & Classical & AE/VAE \\
\midrule
Mean F2 (univariate)     & \textbf{0.683} & 0.167 \\
Mean recall              & \textbf{0.765} & 0.196 \\
Mean precision           & \textbf{0.618} & 0.153 \\
Mean search time / column & \textbf{2.92 s} & 26.69 s \\
\bottomrule
\end{tabular}
\end{table}

\section{Discussion}\label{sec:discussion}
\textbf{Column characteristics determine performance.} 
We noticed high variability in performance per column. In particular, surface pressure and soil columns have tight, predictable distributions, so even small shifts are statistically unusual; ECOD scores each value by how far it sits in the tail, and an injected shift lands there immediately. Temperature is noisier and some injected values overlap natural extremes, so detection varies by climate (F2 from 0.04 in Tokyo to 0.79 in New York). Our results suggest that precipitation outliers are hardest to detect: precipitation is heavily right-skewed, most hours record zero rain, and there is no stable seasonal shape to learn, so the learned detector reaches an F2 of at most 0.20 on this column in every city. Since every injected anomaly passes the rule-based checks, the rule checks catch none of them, so even this low score is an improvement over the rules alone. Still, precipitation benefits least from the learned check, so an engineer may leave it as \texttt{automl: false}. Because both the data contract and the injected faults are per column, per-column detectors are expected to suit this setting; on a single column HBOS reduces to a histogram density and ECOD and COPOD to an empirical tail probability, which is why Optuna chose them for the tight, bounded columns. Running the profiler on a sample before deployment lets an engineer identify such columns early.

\textbf{Threshold trade-off.} The profiler emits a continuous score, so an engineer can require a higher score before flagging. On stable columns this cuts false positives substantially while keeping recall high; on noisy columns (temperature in variable climates) natural extremes and injected anomalies receive similar scores, so raising the threshold cuts both and does not help. Appendix~\ref{app:threshold} reports the per-column effect of threshold overriding.

\textbf{Training on large data.} Real sources hold far more rows than a detector needs; a training window of a few thousand recent rows learns stable patterns while keeping time within the scaling bounds above. Retraining can be added as a recurring Airflow task, so if the data source changes due to seasonal shifts, sensor recalibration, or an upstream update, the next retraining run picks up the change without any manual work.

\textbf{Putting it into practice.} The profiler can be integrated into an ETL pipeline with minimal configuration. Each column requires a single line specifying whether to enable AutoML-based anomaly detection. The system then automatically selects and tunes the appropriate detector, continuously scoring incoming data. Engineers can monitor the scores and override thresholds as needed, but both the fit and the cost depend on the characteristics of the data, so a short pilot on a sample of the target data is what decides whether the profiler is worth enabling for a given column. Cost is data-dependent too: a detector's fit can scale sub- or super-linearly in the number of rows, so the pilot also measures the overhead.

\subsection{Limitations of the Evaluation}\label{sec:limitations}

The evaluation relies on synthetically injected anomalies. Real data quality problems may look different: they may be sustained drift rather than point anomalies, or they may affect multiple columns at once.

Using injected anomalies as ground truth, rather than a dataset with real, labelled quality incidents, is deliberate. An ETL pipeline receives raw data from a source it does not control, so no label exists at the point where the decision has to be made; raw ETL feeds rarely come with documented, labelled incidents, so injection is the practical way to obtain ground truth. Controlled injection gives a known position for every anomaly to score against, at the cost of covering only isolated point shifts, so how strongly the conclusions transfer to real pipelines remains open.

The evaluation domains have strong seasonal patterns and relatively stable distributions. The approach may behave differently on other types of data such as financial transactions or IoT sensor streams with abrupt regime changes. Evaluating the system on a broader and more diverse set of time series problems would strengthen the empirical support for these conclusions.

The comparison between AutoML over classical methods and AutoML over deep anomaly detection methods is heavily influenced by the conditions on which the experiments were carried out, including the search space definition, as well as the rather limited number of iterations of Optuna. In order to draw clear conclusions about the utility of classical methods over deep anomaly detection methods the experiment needs to be repeated under more diverse conditions, including those that favour autoencoders. 

If anomalies already exist in the historical training data, the model will learn to treat them as normal. This is a fundamental limitation of unsupervised learning.

The approach trains one model per column independently. Anomalies that only appear as correlated shifts across multiple columns simultaneously would not be detected by this design.

\section{Conclusion}\label{sec:conclusions}
We developed a system in which AutoML-based anomaly detection was applied within the ETL-pipeline, and evaluated its performance. 
Part of the novelty lies into the integration of the various components. 
We ensured the system is easy to set up across different machines, that the code is easy to run and made it available on GitHub. 

On low-dimensional, seasonal tabular columns, a per-column AutoML search over classical detectors flagged injected point anomalies that pass rule-based checks, at low and predictable cost, and outperformed a search over deep anomaly detection methods under the same selection procedure (4.1 times the mean F2 at about one ninth of the cost); however, given the small deep search space and the 25-trial budget, this comparison should be interpreted with care. 
Effectiveness depends strongly on the column: stable distributions such as surface pressure and soil moisture are detected reliably (F2 0.93 to 1.00), while skewed or noisy columns such as precipitation and temperature in variable climates are not. Integrating detection required one line of configuration per column, and the cost model lets a practitioner estimate overhead from a small sample before committing.

\subsection{Reproducibility and Reusability}
The tooling is openly available and the results are reproducible: the pipeline, the profiler library, the experiment scripts, and the input data are released under an open-source (MIT) licence, and the pipeline runs either on AWS or entirely locally with no cloud account. This lets others replicate the experiments and reuse or extend the profiler as a component in their own pipelines.

\subsection{Future Work}
Several directions remain for future work. Evaluating the approach on domains such as finance, IoT, or e-commerce would establish how well it generalises beyond seasonal data. Extending detection to anomalies that appear only as unusual combinations across several columns would make it more comprehensive. Adding automatic drift detection and retraining triggers would let the system adapt as a source changes over time without manual intervention, and exposing why a record was flagged would help engineers reason about its behaviour in production. Finally, a controlled within-system comparison, running the same detector once at ingestion on raw records and once downstream on the transformed and aggregated tables, would turn the shift-left argument into a direct empirical result for this pipeline.

\subsubsection*{Declaration of AI tool usage.}
AI tools assisted with code implementation (Claude Code), AWS configuration (Amazon Q), and literature discovery and summarisation (Consensus). All code was reviewed and tested, all cited works were read and evaluated, and all analysis, findings, and ideas are the authors' own. The authors take full responsibility for the content.

\bibliographystyle{splncs04}
\bibliography{bibliography}

\clearpage
\appendix

\renewcommand{\theHsection}{app.\Alph{section}}

\section{Per-City Weather Results for Classical and Deep Anomaly Detection Methods}\label{app:autonn}
\begin{table}[H]
\centering
\caption{Full detection results across all cities on the weather dataset (search time in seconds). Model is the detector the search selected for that column: a classical PyOD detector, and the autoencoder type (AE or VAE).}
\label{tab:autonn_full}
\smallskip
{\footnotesize
\setlength{\tabcolsep}{4pt}
\begin{tabular}{@{}l l c r r c r r@{}}
\toprule
City & Column & \multicolumn{3}{c}{Classical} & \multicolumn{3}{c}{AE/VAE} \\
\cmidrule(lr){3-5}\cmidrule(lr){6-8}
 &  & Model & F2 & Time & Model & F2 & Time \\
\midrule
Amsterdam & App.\ Temp.  & LOF  & 0.418 & 1.5 & AE  & 0.006 & 25.9 \\
Amsterdam & Precip.      & LOF  & 0.201 & 7.0 & VAE & 0.000 & 27.8 \\
Amsterdam & Soil Moist.  & LOF  & 0.928 & 1.4 & VAE & 0.174 & 20.5 \\
Amsterdam & Soil Temp.   & LOF  & 0.961 & 1.4 & AE  & 0.044 & 20.3 \\
Amsterdam & Pressure     & ECOD & 0.928 & 1.1 & VAE & 0.882 & 31.6 \\
Amsterdam & Temp.\ 2m    & LOF  & 0.668 & 2.6 & VAE & 0.027 & 40.1 \\
\midrule
London    & App.\ Temp.  & LOF  & 0.855 & 1.4 & VAE & 0.024 & 20.1 \\
London    & Precip.      & LOF  & 0.115 & 7.5 & VAE & 0.014 & 25.5 \\
London    & Soil Moist.  & LOF  & 0.985 & 1.4 & AE  & 0.044 & 28.6 \\
London    & Soil Temp.   & LOF  & 0.936 & 1.4 & AE  & 0.021 & 18.3 \\
London    & Pressure     & ECOD & 0.955 & 1.1 & VAE & 0.935 & 32.6 \\
London    & Temp.\ 2m    & LOF  & 0.137 & 4.3 & AE  & 0.010 & 18.6 \\
\midrule
New York  & App.\ Temp.  & LOF  & 0.768 & 2.6 & VAE & 0.000 & 34.5 \\
New York  & Precip.      & LOF  & 0.154 & 8.0 & VAE & 0.016 & 23.9 \\
New York  & Soil Moist.  & LOF  & 0.997 & 1.4 & AE  & 0.029 & 22.6 \\
New York  & Soil Temp.   & LOF  & 0.787 & 1.5 & AE  & 0.043 & 21.2 \\
New York  & Pressure     & ECOD & 0.934 & 1.1 & AE  & 0.942 & 25.6 \\
New York  & Temp.\ 2m    & LOF  & 0.792 & 4.5 & AE  & 0.022 & 20.7 \\
\midrule
Paris     & App.\ Temp.  & LOF  & 0.833 & 1.4 & AE  & 0.012 & 27.7 \\
Paris     & Precip.      & LOF  & 0.157 & 7.7 & VAE & 0.022 & 29.2 \\
Paris     & Soil Moist.  & LOF  & 0.949 & 4.3 & VAE & 0.030 & 42.1 \\
Paris     & Soil Temp.   & LOF  & 0.941 & 1.4 & VAE & 0.041 & 19.6 \\
Paris     & Pressure     & HBOS & 0.944 & 1.1 & AE  & 0.676 & 37.1 \\
Paris     & Temp.\ 2m    & LOF  & 0.259 & 5.1 & AE  & 0.012 & 17.9 \\
\midrule
Tokyo     & App.\ Temp.  & LOF  & 0.898 & 1.4 & AE  & 0.024 & 29.0 \\
Tokyo     & Precip.      & LOF  & 0.130 & 7.8 & AE  & 0.013 & 19.9 \\
Tokyo     & Soil Moist.  & LOF  & 0.973 & 1.4 & AE  & 0.042 & 36.8 \\
Tokyo     & Soil Temp.   & LOF  & 0.887 & 1.4 & VAE & 0.076 & 18.8 \\
Tokyo     & Pressure     & ECOD & 0.968 & 1.1 & VAE & 0.789 & 28.9 \\
Tokyo     & Temp.\ 2m    & COPOD& 0.038 & 2.4 & AE  & 0.027 & 35.2 \\
\bottomrule
\end{tabular}}
\end{table}

\section{Threshold Overriding}\label{app:threshold}
\begin{table}[H]
\centering
\caption{False-positive rate and F2 before and after threshold overriding, averaged over five cities. Overridden thresholds were determined after the experiment using a script that balances false-positive rate and F2, with injected anomalies treated as ground truth. They show how far an engineer's override can move the operating point away from the profiler's default; the default columns are the result of the automatic search. FP reduction is the mean of the per-city reductions, so it does not follow directly from the averaged FP rates.}
\label{tab:threshold_summary}
\smallskip
\begin{tabular}{@{}l l r r r r r@{}}
\toprule
Column & Model & \multicolumn{2}{c}{Default} & \multicolumn{2}{c}{After tuning} & FP \\
\cmidrule(lr){3-4}\cmidrule(lr){5-6}
 & & FP rate & F2 & FP rate & F2 & reduction \\
\midrule
Temperature 2m   & LOF  & 2.38\% & 0.379 & 1.20\% & 0.362 & 37\% \\
Apparent Temp.   & LOF  & 0.30\% & 0.754 & 0.15\% & 0.680 & 47\% \\
Soil Temp.       & LOF  & 0.13\% & 0.902 & 0.08\% & 0.780 & 41\% \\
Precipitation    & LOF  & 0.09\% & 0.151 & 0.00\% & 0.134 & 74\% \\
Surface Pressure & ECOD & 0.07\% & 0.946 & 0.02\% & 0.848 & 59\% \\
Soil Moisture    & LOF  & 0.05\% & 0.966 & 0.04\% & 0.855 & 16\% \\
\bottomrule
\end{tabular}
\end{table}

\clearpage
\section{Search Space}\label{app:searchspace}
For AutoML over classical methods, the detector family is itself a categorical choice over the five classical detectors in Table~\ref{tab:searchspace}, searched jointly with their hyperparameters. AutoML over deep anomaly detection methods uses the same procedure and budget of 25 trials, but searches only the AE/VAE block at the bottom of the table: the model type (AE or VAE) is a categorical choice, searched jointly with the architecture and training settings listed there. Both approaches share the \texttt{contamination} range. Inputs are median-imputed and standardised. During the search, both steps are fitted on the 70\% training split and each configuration is scored on the 30\% validation split. After selection, preprocessing and model are refitted on all data and the reported F2 is computed on all data, including the validation split. There is no separate test set, so the reported scores are optimistic.

\begin{table}[H]
\centering
\caption{We employ a combined algorithm selection and hyperparameter optimisation (CASH) search space~\cite{thornton2013auto}. The search space starts with a categorical algorithm selection choice (resp.\ between the classical methods or between the autoencoders). For the classical methods, the hyperparameters are conditioned on the selected algorithm; AE and VAE share one space. Random seeds (e.g., Isolation Forest and Optuna's TPE sampler) are fixed to 42. All methods have a hyperparameter called \texttt{contamination}, which sets the decision threshold as the fraction of training instances flagged; it does not affect the anomaly scores. It is a hyperparameter of the method and does not change how many anomalies we inject. It is searched, not set to the injected rate, but with the F2-based objective the selected values approach that rate.}
\label{tab:searchspace}
\smallskip
{\footnotesize
\begin{tabular}{@{}l l l@{}}
\toprule
Detector & Hyperparameter & Range \\
\midrule
all             & \texttt{contamination} & 0.001 to 0.20, log-uniform \\
\midrule
IForest         & \texttt{n\_estimators} & 50 to 200 \\
                & \texttt{max\_samples}  & 0.3 to 1.0 \\
\midrule
LOF             & \texttt{n\_neighbors}  & 5 to 100 \\
                & \texttt{leaf\_size}    & 10 to 80 \\
                & Minkowski metric & $p=2$ (constant) \\
\midrule
HBOS            & \texttt{n\_bins}       & 5 to 50 \\
                & \texttt{alpha}         & 0.01 to 0.5 \\
                & \texttt{tol}           & 0.05 to 0.9 \\
\midrule
COPOD, ECOD     & none beyond \texttt{contamination} & \\
\midrule
AE, VAE         & hidden layers  & 1 to 3 \\
                & first-layer width & 4 to 16, halved per further layer \\
                & activation     & ReLU, tanh, ELU, LeakyReLU (slope 0.1) \\
                & learning rate  & $10^{-4}$ to $10^{-2}$, log-uniform \\
                & epochs         & 20 to 100 \\
                & batch size     & 128, 256, 512 \\
\bottomrule
\end{tabular}}
\end{table}

\end{document}